\documentclass[conference]{IEEEtran}
\IEEEoverridecommandlockouts
\usepackage{cite}
\usepackage{amsmath,amssymb,amsfonts}
\usepackage{graphicx}
\usepackage{booktabs}
\usepackage{multirow}
\usepackage{xcolor}
\usepackage[hidelinks]{hyperref}
\usepackage{url}

\newcommand{\MainOursOne}{91.7\%}
\newcommand{\MainOursTwo}{97.1\%}
\newcommand{\MainOursSD}{3.0\,mm}

\newcommand{\MainUncOne}{75.8\%}
\newcommand{\MainUncTwo}{75.8\%}
\newcommand{\MainUncSD}{4.9\,mm}

\newcommand{\MainRandOne}{81.3\%}

\newcommand{\MainGeomOne}{90.8\%}
\newcommand{\MainGeomTwo}{92.9\%}

\newcommand{\MainFixOne}{78.8\%}

\newcommand{\MainDFixVisTwenty}{+16.7 [+6.7, +28.3]}
\newcommand{\MainDFixVisTwentyFive}{+23.3 [+13.3, +35.0]}

\newcommand{\MainOursOutside}{94\%}

\newcommand{\MainOursObsMiss}{13\%}

\newcommand{\MainOursObsPad}{60\%}
\newcommand{\MainOursObsFlange}{20\%}

\newcommand{\MainUncSameSecond}{72\%}

\newcommand{\MainFailN}{223}
\newcommand{\MainFailMoved}{86\%}
\newcommand{\MainFailMedian}{62\,mm}
\newcommand{\MainTouchMovedTotal}{2.7\,mm}
\newcommand{\MainTouchMovedMedian}{0.08\,mm}

\newcommand{\MainCountA}{71.7\%}

\newcommand{\MainCountAVisTen}{53\%}

\newcommand{\MainCountBone}{92.5\%}

\newcommand{\MainCountBoneVisTen}{77\%}

\newcommand{\MainCountBtwo}{96.7\%}

\newcommand{\MainCountBtwoVisTen}{93\%}

\newcommand{\MainCountCEightFive}{93.3\%}
\newcommand{\MainCountCEightFiveTouches}{1.07}

\newcommand{\MainTenPredOne}{0.87}
\newcommand{\MainTenObsOne}{0.77}

\newcommand{\MainBrier}{0.063}

\newcommand{\MainCalibHiShare}{69\%}
\newcommand{\MainCalibHiObs}{99\%}
\newcommand{\MainCalibLoN}{22}
\newcommand{\MainCalibLoObs}{41\%}
\newcommand{\MainBranchFailN}{55}
\newcommand{\MainBranchFailMoved}{91\%}
\newcommand{\MainBranchFailMedian}{121\,mm}

\newcommand{\MainVlmNoTouch}{75.8\%}
\newcommand{\MainVlmTouch}{91.7\%}
\newcommand{\MainVlmDiff}{+15.8 points (95\% CI [+8.3, +24.2]; discordant 24 vs.\ 5; McNemar $p<0.001$)}

\newcommand{\RichOursOne}{95.4\%}
\newcommand{\RichOursTwo}{95.0\%}

\newcommand{\RichUncOne}{88.8\%}

\newcommand{\RichCountBone}{96.7\%}

\newcommand{\GeoGainOursTwo}{+3.8 points (95\% CI [+1.3, +6.7]; discordant 10 vs.\ 1; McNemar $p=0.012$)}

\newcommand{\GeoOursOne}{89.6\%}
\newcommand{\GeoOursTwo}{93.3\%}
\newcommand{\GeoUncOne}{75.0\%}

\newcommand{\HeightTouches}{480}
\newcommand{\NoiseFlips}{13}
\newcommand{\MainHitUncOne}{90.8\%}

\newcommand{\MainHitUncTwo}{96.3\%}

\newcommand{\BoxOursOne}{92.5\%}

\newcommand{\BoxHitUncOne}{76.7\%}

\newcommand{\BoxUncOne}{72.9\%}

\newcommand{\MainHitUncHit}{50\%}
\newcommand{\MainUncHit}{99\%}

\newcommand{\BoxOursFar}{4\%}
\newcommand{\BoxOursSD}{2.9\,mm}
\newcommand{\BoxHitUncFail}{56}
\newcommand{\BoxHitUncFailFar}{51}
\newcommand{\BoxHitUncFar}{76\%}
\newcommand{\BoxHitUncSD}{3.9\,mm}

\newcommand{\BoxStillN}{170}
\newcommand{\BoxStillOurs}{91.8\%}
\newcommand{\BoxStillHitUnc}{71.2\%}
\newcommand{\BoxStillTwoN}{205}
\newcommand{\BoxStillTwoOurs}{95.6\%}
\newcommand{\BoxStillTwoHitUnc}{86.3\%}

\newcommand{\BoxRandMovedOne}{35}

\newcommand{\HoldBtwo}{96.7\%}

\newcommand{\HoldBthree}{97.5\%}

\newcommand{\HoldBfour}{94.2\%}

\newcommand{\VlmPtN}{120}
\newcommand{\VlmPtSmallBasic}{0.8\%}
\newcommand{\VlmPtLargeBasic}{0.8\%}
\newcommand{\VlmPtSmallInformed}{43.3\%}
\newcommand{\VlmPtLargeInformed}{61.7\%}

\newcommand{\VlmPtAlwaysC}{57\%}
\newcommand{\VlmPtAlwaysD}{65\%}

\newcommand{\VlmPtPredVsLarge}{+14.2 points (95\% CI [+3.3, +25.0]; discordant 32 vs.\ 15; McNemar $p=0.019$)}
\newcommand{\SplitNNOne}{91.7\%}
\newcommand{\SplitNNTwo}{97.1\%}
\newcommand{\SplitTNOne}{90.8\%}
\newcommand{\SplitTNTwo}{97.5\%}
\newcommand{\SplitNTOne}{91.3\%}
\newcommand{\SplitNTTwo}{94.2\%}
\newcommand{\SplitTTOne}{90.8\%}
\newcommand{\SplitTTTwo}{92.9\%}

\newcommand{\MainDUncOnePt}{15.8}

\newcommand{\MainDRandOnePt}{10.4}

\newcommand{\MainDGeomTwoPt}{4.2}

\newcommand{\MainGeomVsUncPt}{15.0}

\newcommand{\MainDHitUncOnePt}{0.8}

\newcommand{\BoxDHitUncOnePt}{15.8}
\newcommand{\BoxDHitUncTwoPt}{18.3}
\newcommand{\BoxDUncOnePt}{19.6}

\newcommand{\SplitDGraspTTwoPt}{4.6}
\newcommand{\SplitDGraspNTwoPt}{2.9}

\newcommand{\CamYawMean}{2.6$^\circ$}
\newcommand{\CamYawPNinetyFive}{6.8$^\circ$}

\newcommand{\CamYawMax}{16.6$^\circ$}
\newcommand{\CamFrontMean}{1.7\,mm}
\newcommand{\CamFrontPNinetyFive}{3.3\,mm}

\newcommand{\Ours}{Ours}
\newcommand{\Unc}{MaxUnc}
\newcommand{\HitUnc}{Cond1-Only}
\newcommand{\Rand}{Random}
\newcommand{\Geom}{Ours-Distance}
\newcommand{\Fix}{Ours-FixedShape}

\begin{document}

\title{Where to Touch to Grasp a Partially Occluded Part:\\Touching Where the Grasp Success Probability Rises Most}

\newcommand{\AuthorName}{Naoshi Nishihashi}
\newcommand{\AuthorEmail}{naoshi2484@gmail.com}

\author{\IEEEauthorblockN{\AuthorName}
\IEEEauthorblockA{Independent Researcher\\
Japan\\
\AuthorEmail}}

\maketitle

\begin{abstract}
Small parts on a shelf are often only partly visible, because the shelf board above hides their back from the robot's head camera. Yet the section that the robot can grasp may be in the hidden part. We ask whether a robot can locate this graspable section just by lightly touching the part from above with one finger. Each touch tells only whether there is a tall section of the part around that point. In simulation with two part types, this simple touch was enough to grasp the part with a high success rate, without knowing its whole shape. But where to touch matters. Touching where the result is already known tells nothing new. Even an unpredictable result does not help if it says nothing about where the graspable section is. Our rule chooses points where the result is unpredictable and narrows down where that section is. To do so, it keeps many candidate shapes that fit the camera image and touches where the expected grasp success after the touch is highest, as predicted by a small neural network trained on 8,000 simulated grasps. We tested it in MuJoCo with a Unitree G1 humanoid and a three-finger hand, on 240 layouts for each of two part types. For a part with a low flange in front of a graspable body, success after one touch was \MainOursOne. Touching where the shape is most uncertain gave only \MainUncOne, because the finger hit the body almost every time. Touching where the result is hardest to predict gave \MainHitUncOne, because on this part such points lie only near the edges of the body, so the result narrows down where the body is. We then added a box behind the body that is too wide to grasp. Our rule kept \BoxOursOne, but touching where the result is hardest to predict fell to \BoxHitUncOne, as it often touched around the box instead of the body. The code, trained model, and raw results are public.
\end{abstract}

\section{Introduction}
\begin{figure*}[t]
\centering
\includegraphics[width=\textwidth]{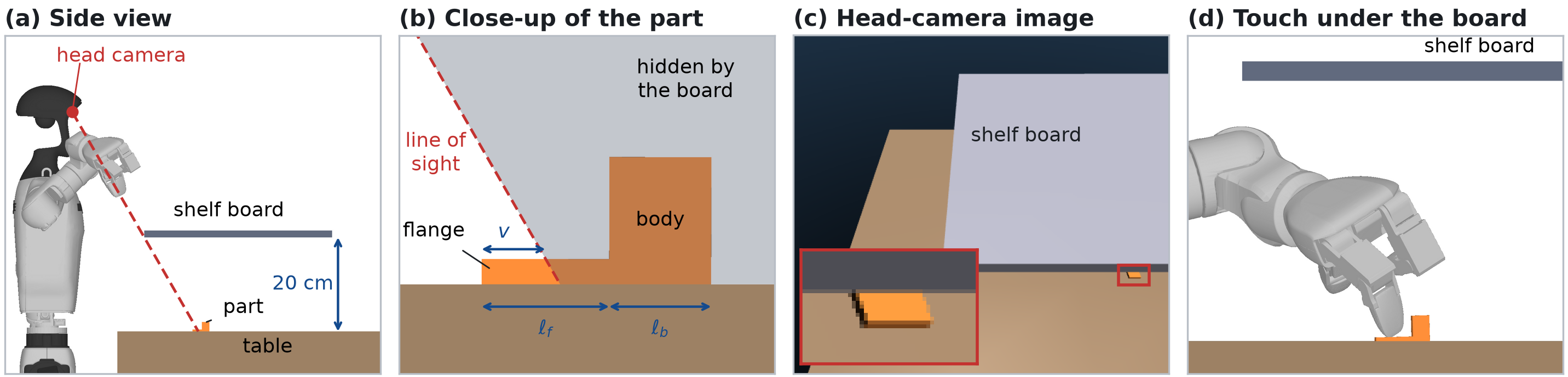}
\caption{Experimental setup (MuJoCo rendering). (a) The robot stands in front of a table with a shelf board 20\,cm above it. The line of sight from the head camera past the front edge of the board reaches only the front of the part. (b) Close-up of the part from the side (flange 20\,mm, body 16\,mm). The camera sees only the front $v$ of the flange top; here $v=10$\,mm. The body, the section that can be pinched, is hidden. (c) The same layout in the head-camera image. The inset enlarges the part. (d) The middle finger touches the part from above, under the board (layout 56, the layout of Fig.~\ref{fig:layout56}). The colors in the side views were changed for visibility.}
\label{fig:setup}
\end{figure*}

Humanoid robots in factories and warehouses often pick parts from shelves, where the board above blocks the head camera and leaves only the front of a part visible (Fig.~\ref{fig:setup}). For some parts, however, where to pinch depends on the shape of the section hidden by the board, such as where the part becomes tall enough to pinch. A grasp planned from the visible section alone then often fails. A missed grasp under a shelf also moves the part, because the hand drags or flicks it when pulling out. In two of our simulation experiments, \MainFailMoved{} and \MainBranchFailMoved{} of the failed grasps moved the part by more than 10\,mm (Appendix~\ref{app:pairs}). It is therefore safer to touch the part lightly before grasping than to learn from failed grasps.

The simplest touch is a light touch from above with one finger. The robot lowers the finger until it stops and judges from its height whether there is a tall section of the part around that point. This needs no tactile sensor array, only the fingertip height and a way to detect light contact. The question is whether so simple a touch can locate the graspable section. Such a touch says little about the shape by itself, so the answer depends on where the robot touches. Many works complete a partly seen shape by touch and then grasp~\cite{rustler2022actvh,rustler2023efficient,defarias2021simultaneous,rustler2026shapegrasp}. A common rule is to touch where the shape is most uncertain~\cite{rustler2022actvh,dragiev2013uncertainty,kissoum2023tactile}. This is a good rule for reconstructing the shape, but not always for grasping. To grasp the part, the robot does not need the whole shape; it only needs to know where the graspable section is.

We argue that such a touch helps the grasp only if the touch point meets two conditions. \emph{Condition 1}: the robot cannot predict the result before touching. If it can, the touch tells nothing new. A point where the \emph{shape} is uncertain need not meet this condition: the finger is wide, so it may hit the body whichever shape is true. \emph{Condition 2}: the result narrows down where the graspable section is. An unpredictable result about another section of the part does not help the robot grasp. Condition 2 implies Condition 1, because a predictable result cannot narrow anything down. We state them separately because a touch can meet Condition 1 and still fail Condition 2, and because Condition 1 can be checked without a model of grasp success.

Our rule covers both conditions with one quantity, the \emph{expected best grasp success after the touch}. This quantity rises only if the result is uncertain and changes where to grasp. The robot keeps many shape candidates that fit what the camera sees. The grasp success for each candidate and grasp point comes from a small neural network, trained on simulated grasps with randomized friction, mass, and finger gains. As in Lundell et al.~\cite{lundell2019robust}, we average this success over the candidates, but we use it to choose where to touch, not only where to grasp. Gathering only the information that a decision needs is an established idea~\cite{javdani2014near}, and DA-GRD~\cite{wang2026dagrd} recently applied it to grasping a known object whose pose changed after perception. We use this idea to find a hidden \emph{shape} under a shelf by touching with one finger, and we test when each of the two conditions is needed.

Our contributions are:
\begin{enumerate}
\item \textbf{Two conditions for the touch point, and a rule based on them.} To locate the graspable section with only a light touch by one finger, the touch point must meet two conditions.
  \begin{itemize}
  \item Condition 1: the result cannot be predicted before touching.
  \item Condition 2: the result narrows down where the graspable section is.
  \end{itemize}
  Our rule chooses the point where the grasp success after the touch is expected to be highest. This single criterion takes both conditions into account.
\item \textbf{A test of when each condition is needed.} In simulation, a humanoid takes a part from under a shelf board. We compare ways to choose the touch point on 240 layouts for each of two part types. For a part with only a flange and a graspable body, considering Condition 1 alone, that is, touching where the result is hardest to predict, gave \MainHitUncOne{} after one touch, about the same as our rule (\MainOursOne). On this part, the result is unpredictable only near the edges of the body, so Condition 2 is met as well. For a part with an additional box that cannot be grasped, Condition 1 alone often led to touches around the box, and success fell to \BoxHitUncOne. Our rule, which also considers Condition 2, reached \BoxOursOne.
\item \textbf{An analysis of shape estimation and the number of touches,} on the part with only a flange and a graspable body. When the robot assumed an average shape and estimated only the part's position and yaw, success after one touch was \MainFixOne. Stopping once the position of the front edge of the graspable section (the body) was narrowed down enough gave 97.5\% on the 120 layouts used to set this rule and on two further sets of 120, about the same as always touching twice, with fewer touches.
\end{enumerate}

\section{Related Work}

\textbf{Visuo-haptic shape completion for grasping.} Act-VH~\cite{rustler2022actvh} completes a single-view shape with an implicit neural network and touches where the completed shapes disagree most. On a real two-finger gripper, five touches raised grasp success from 38\% to 80\%. In that work, the objects are fixed to the table. VISHAC~\cite{rustler2023efficient} is faster and re-estimates the object position after every touch, so the objects may move. Both stop after a preset number of touches (VISHAC also after a time limit). De Farias et al.~\cite{defarias2021simultaneous} model the shape as a Gaussian-process implicit surface and refine it with the contacts of grasp attempts. ShapeGrasp~\cite{rustler2026shapegrasp} grasps without touching first and, after a failure, corrects the shape from the finger contacts; it evaluates grasps by physics simulation on one completed shape. Tactile-only methods~\cite{kamtikar2026tactful,pai2023tactofind,kissoum2023tactile} localize, identify, or reconstruct objects. We instead narrow the candidates with vision and choose touches for grasping.

\textbf{Grasping under uncertainty.} Lundell et al.~\cite{lundell2019robust} generate many shape candidates and pick the grasp with the best average quality, but do not touch. Dex-Net 2.0~\cite{mahler2017dexnet2} learns grasp success from large synthetic data. Hsiao et al.~\cite{hsiao2011robust} keep a belief over the object pose and update it by touch while grasping. We train one success model on physics trials. It takes a shape candidate and a grasp point and predicts success, so variation in friction, mass, and finger control is averaged within the training data.

\textbf{Task-driven active exploration.} Dragiev et al.~\cite{dragiev2013uncertainty} use the variance of a Gaussian-process implicit surface to plan both grasps that explore the shape and grasps that should succeed, but leave open when to switch between them. Kissoum~\cite{kissoum2023tactile} chooses tactile probes by information gain on the shape and measures reconstruction accuracy. Javdani et al.~\cite{javdani2014near} choose tests that reduce uncertainty only as far as the next decision needs, and apply this to locating an object by touch. DA-GRD~\cite{wang2026dagrd} uses a geometric tolerance to score probes by whether a grasp will work, and stops narrowing the object pose once it will. Learning to Grasp Without Seeing~\cite{murali2018grasp} scans a workspace by touch with a particle filter. On the vision side, active-perception methods move the camera to see hidden regions~\cite{luo2026recovering,liu2026sapave}. Like Javdani et al.\ and DA-GRD, we gather only what the grasp needs, but our unknown is the hidden shape. We also separate two reasons why a touch can be useless: its outcome is predictable, or it does not concern the graspable section. A version of our method that fixes the shape at mid-range lengths and estimates only the pose (\Fix) shows how much estimating the shape raises success.

\textbf{Occlusion and touch.} Jiang et al.~\cite{jiang2026touchmatter} show on hardware that touch and force matter more as clutter and occlusion grow. Caddeo et al.~\cite{caddeo2026physgen} reconstruct shapes hidden by the hand from joint sensing and multiple contacts. DexTacWAM~\cite{yuan2026dextacwam} grasps hidden objects with a visuo-tactile world-action model and notes that demonstrations of successful grasps alone cannot teach probing or recovery. These works study objects on a table, hidden by themselves, the hand, or clutter. We did not find earlier work on touching to grasp a part whose back is hidden by a shelf board.

\section{Problem Setup}

\begin{figure*}[t]
\centering
\includegraphics[width=\textwidth]{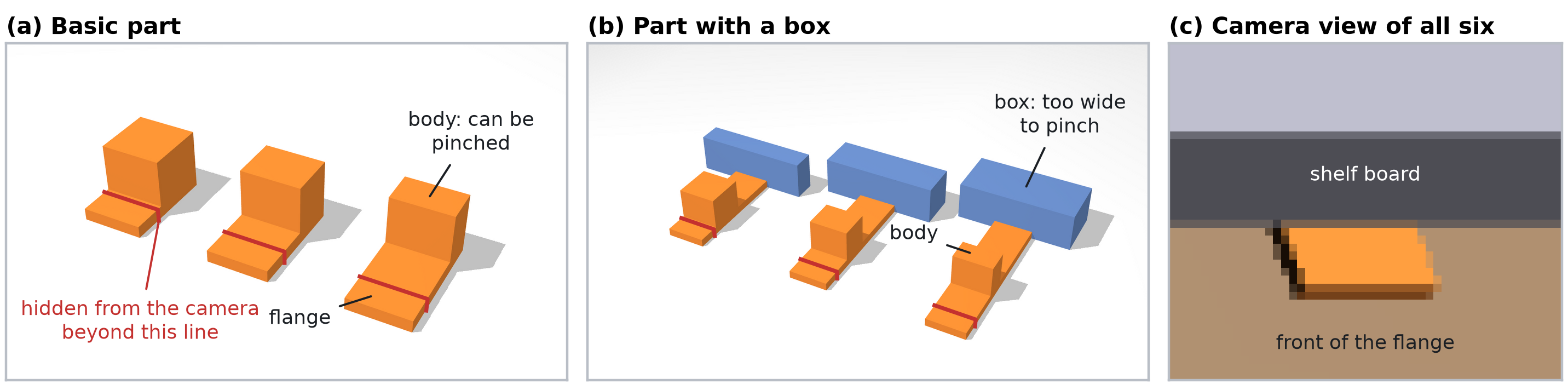}
\caption{The two part types (MuJoCo rendering). (a) Basic part: a flange and a body that can be pinched. (b) Part with a box: behind the body, a low plate carries a box that is too wide to pinch. The red lines mark a visible length of $v=10$\,mm; everything beyond them is hidden by the board. (c) The same six parts seen from the head camera, enlarged. All six look the same, yet the place to pinch depends on where the body begins. The parts are examples; in the experiments, all lengths are drawn at random for each layout.}
\label{fig:shapes}
\end{figure*}

\textbf{Shape family.} The basic part (Fig.~\ref{fig:shapes}(a)) is one rigid object with a low flange in front (4\,mm high) and a graspable body behind it ($W=20$\,mm wide and high). The shape type is known, but two lengths are not: the flange length $\ell_f\in[10,30]$\,mm and the body length $\ell_b\in[12,20]$\,mm. The state is
\begin{equation}
\theta=(x_f, y, \psi, \ell_f, \ell_b),
\end{equation}
where $(x_f,y)$ is the center of the front face and $\psi$ is the yaw. With $a$ as the distance from the front face along the part axis, the body occupies $a\in[\ell_f,\ell_f+\ell_b]$. Pinching only the flange does not lift the part. The robot knows that the body is the graspable section, but not where it is. We also use a second part type, with a box behind the body that is too wide to pinch (Fig.~\ref{fig:shapes}(b), Sec.~\ref{sec:box}).

\textbf{Visibility.} The part lies under a board 20\,cm above the table (Fig.~\ref{fig:setup}), which hides everything on the flange top that is more than $v$ behind the front face, with $v\in\{10,15,20,25\}$\,mm. We call $v$ the visible length. At $v=10$\,mm the body is never visible, while at $v=25$\,mm the camera sees the body front edge in 55\% of layouts; the body is taller than the flange, so the board hides it earlier.

\textbf{Observations.} The robot first gets segmentation and depth from the head camera. It then touches the part lightly from above at a point $u$, which tells only whether there is a tall section of the part around $u$. If the finger comes to rest on a tall section, the outcome is a hit; otherwise, it is a no-hit:
\begin{equation}
o\in\{\textsc{hit},\ \textsc{no-hit}\}.
\end{equation}
On the basic part, the tall section is always the body. On the part with a box, it can also be the box, and the robot cannot tell which one it hit. \textsc{no-hit} covers both landing on the low flange and reaching the table. On the basic part, the touch position tells which of the two happened: a no-hit near the front is on the flange, and a no-hit farther back is on the table. Merging them therefore loses almost no information. Let $a$ now be the position of the touch along the part axis. The finger is wide, so it hits the body from 11\,mm in front of it to 12\,mm behind it (Sec.~\ref{sec:obs}). A no-hit on the flange therefore needs $a<19$\,mm, and a no-hit on the table behind the part needs $a\ge34$\,mm.

\begin{figure}[t]
\centering
\includegraphics[width=\linewidth]{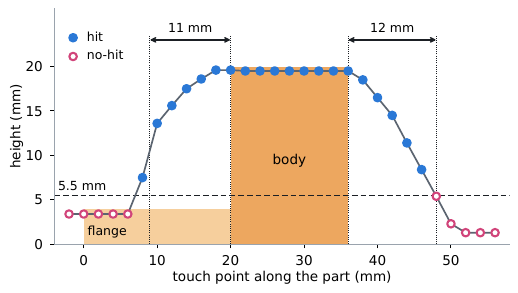}
\caption{Height at which the fingertip stopped, for touches every 2\,mm along a part of known shape (flange 20\,mm, body 16\,mm). A height of 5.5\,mm or more is a \textsc{hit}. Near the edges, the pad of the finger rests on the body and the tip hangs beside it. The dotted lines show the range in which our model predicts a \textsc{hit}.}
\label{fig:height}
\end{figure}

The robot reads the outcome from the height where the fingertip stops: if it stops at least 5.5\,mm above the table, the outcome is \textsc{hit} (Fig.~\ref{fig:height}, Appendix~\ref{app:sensing}). The finger does not always land on its tip: when its pad catches an edge of the 20\,mm-high body, the tip hangs beside the body and stops lower than the body top. Even so, a small error in the height rarely changes the outcome, for two reasons. First, on a part aligned with the hand, a body contact near the flange stops the fingertip at 7.5\,mm or higher, and a flange contact at 3.4\,mm. Second, past the back edge of the body, the finger pad can rest on that edge. The farther back the robot touches, the lower the fingertip stops. About 12\,mm past the edge, the fingertip height falls below 5.5\,mm, and the outcome changes from \textsc{hit} to \textsc{no-hit}. Around there, touching 1\,mm farther back lowers the fingertip by about 1.5\,mm. A 1\,mm error in the height therefore shifts the point where the outcome changes by only about 0.7\,mm.

In simulation, we add a Gaussian error with a standard deviation of 1\,mm to the fingertip height to imitate sensor error. Only as a reference, Sec.~\ref{sec:obsres} tests a richer touch that also tells which part of the finger made contact.

\textbf{Grasp and success.} To grasp, the robot moves its hand under the board to above the grasp point $g$, pinches with the middle finger and thumb, pulls the part out, and lifts it. The grasp succeeds ($S=1$) if the part is at least 4\,cm above its initial height after a 2\,s hold. Success depends on $\theta$, $g$, and unobserved physics $\xi$ (friction, mass, and finger-control gain).

\textbf{Goal.} The goal is to choose touch points that maximize grasp success after $k$ touches. The main evaluation uses $k=1$.

\section{Method}

\begin{figure*}[t]
\centering
\includegraphics[width=0.92\textwidth]{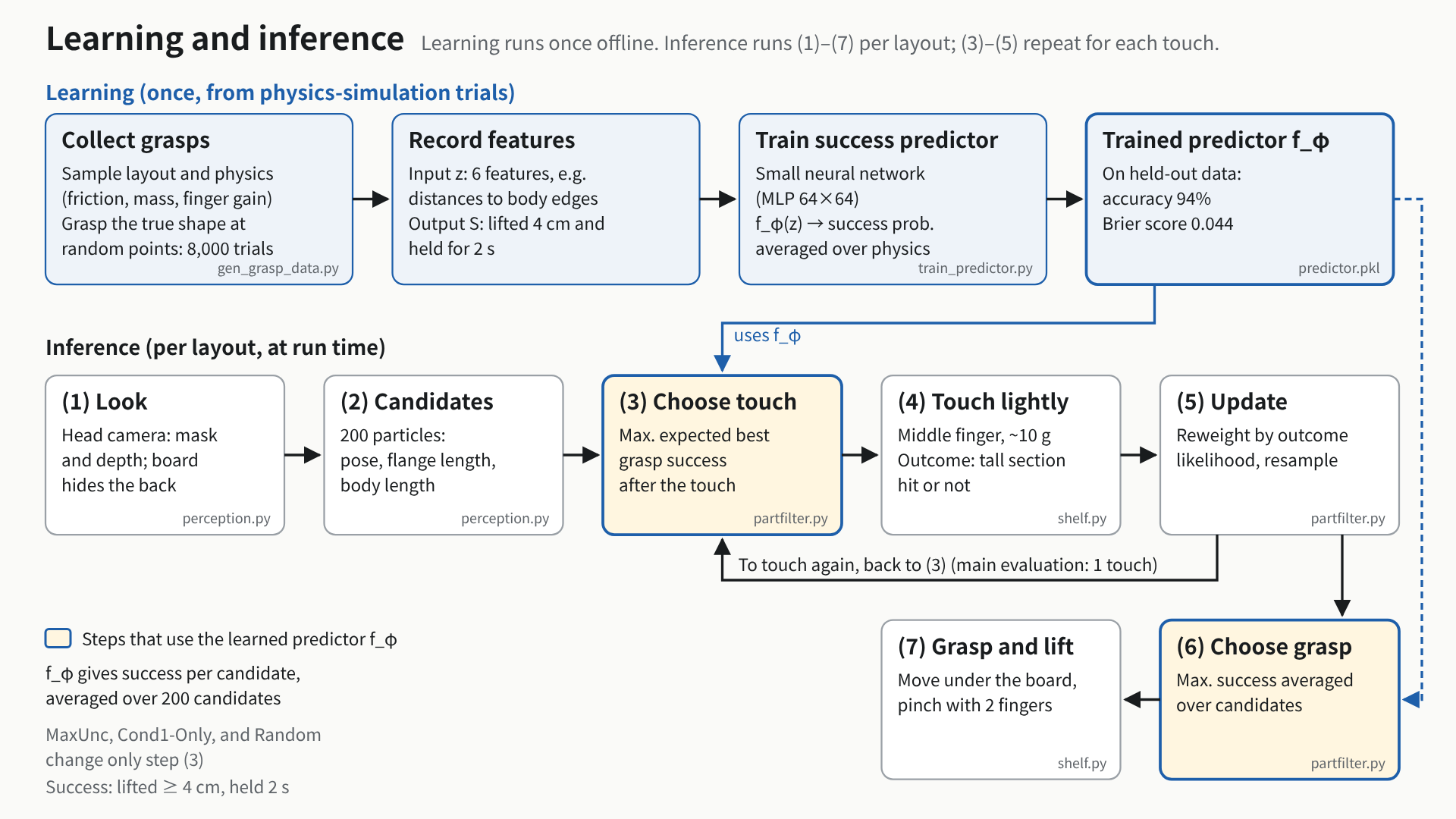}
\caption{Learning and inference. Top: a success predictor $f_\phi$ is trained once from 8,000 simulated grasps (Sec.~\ref{sec:setup}). Bottom: for each layout, the camera initializes 200 shape candidates (Sec.~\ref{sec:init}). The robot chooses a touch point (Sec.~\ref{sec:touchsel}), touches, and updates the candidates (Sec.~\ref{sec:obs}), and then grasps at the point with the highest averaged success (Sec.~\ref{sec:pred}). The compared rules differ only in step (3) of the figure, except that \Geom{} also changes the grasp point in step (6) and \Fix{} does not estimate the shape. File names refer to the public code.}
\label{fig:pipeline}
\end{figure*}

The robot's belief, that is, which values of $\theta$ it considers likely, is a set of $N=200$ particles $\{\theta_i\}_{i=1}^{N}$, each of which is one shape candidate. The camera initializes the particles, and each touch updates them. The robot chooses touch and grasp points from the success probability averaged over the particles (Fig.~\ref{fig:pipeline}).

\subsection{Initialization from the camera}\label{sec:init}
The camera gives two kinds of information: the pixels that show the part (the mask) and the distance to each pixel (the depth). We estimate the part's position from the mask. However, the part is only about 20 pixels wide, so even small errors at the mask boundary hide differences in yaw. We therefore take the yaw, and whether the body is visible, from the depth. Appendix~\ref{app:setup} gives the details.

(i) \emph{Yaw}: From the depth, we take points along the front edge of the flange and fit a line. The slope of this line gives the yaw of the part.

(ii) \emph{Position}: We make 3,000 candidates with different positions and shapes, and compute how each would look to the camera if it were under the board. We compare this with the actual mask and draw 200 particles, choosing candidates that match better with higher probability.

(iii) \emph{Body}: If the depth shows points higher than the flange, the body is visible, and we set its front edge from these points. If not, the body is somewhere the board hides. We then redraw the flange length uniformly within the range where the body would be hidden.

On the 240 layouts of the main comparison, the estimated part yaw was off by \CamYawMean{} on average (\CamYawPNinetyFive{} at the 95th percentile, \CamYawMax{} at most). The front-face position was off by \CamFrontMean{} on average (\CamFrontPNinetyFive{} at the 95th percentile).

\begin{figure*}[t]
\centering
\includegraphics[width=\textwidth]{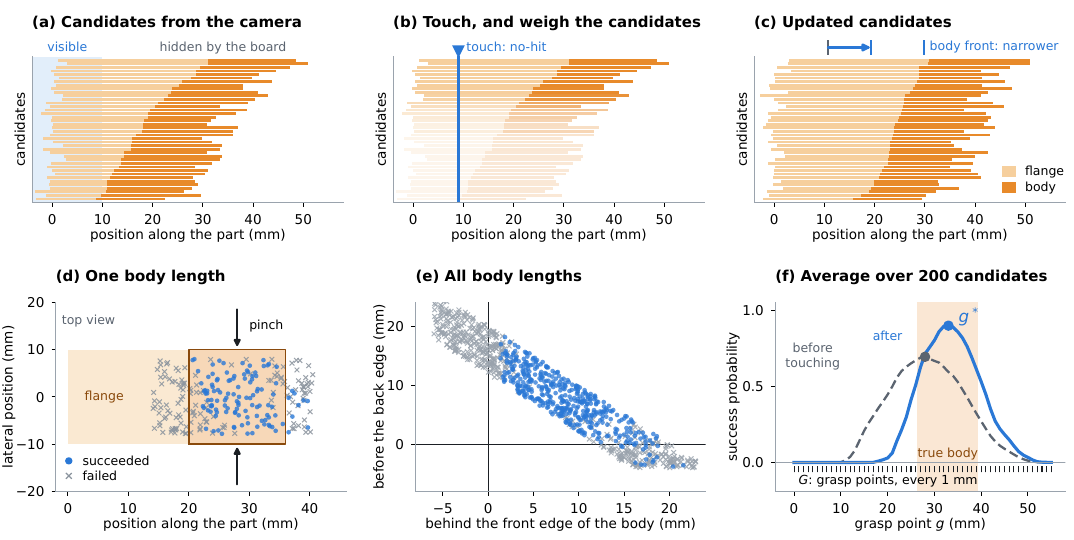}
\caption{How one touch changes the grasp (layout 56, \Ours; computed with the estimator and network used in the experiments). Positions are measured from the estimated front face. (a) Candidates (particles) that fit the camera image; 40 of the 200 are shown, sorted by where the body begins. (b) The robot touches at the blue line, and the outcome is a no-hit. Candidates that predicted a hit there get a low weight (pale). (c) Candidates after resampling. The blue ticks above mark where the body is now estimated to begin (5th--95th percentiles of all 200 candidates), and the arrow shows how far the near end moved from its position before the touch (gray tick). The range narrowed from 18.0 to 10.5\,mm. (d) Simulated grasps used to train $f_\phi$, for parts with a body length of 15--17\,mm, seen from above. Each mark is the point between the thumb and the fingers, which close along the arrows (260 of 1,991 grasps; drawn on a part with a 20\,mm flange and a 16\,mm body). (e) The same for all body lengths (900 of the 8,000 grasps, lateral offset below 3\,mm; marks as in (d)). The axes are the distances from the front and back edges of the body, so the upper right is on the body. Most grasps a few millimeters inside both edges succeed. (f) Success at each grasp point, predicted by $f_\phi$ for each of the 200 candidates and averaged, before and after the touch. The robot grasps at $g^*$, the best point in $G$, which moves from 28 to 33\,mm.}
\label{fig:example}
\end{figure*}

\subsection{Learned grasp success for each shape candidate}\label{sec:pred}
A small multilayer perceptron $f_\phi$ predicts whether pinching candidate $\theta$ at grasp point $g$ succeeds. Its input $z(\theta,g)$ has six features: the distance from the body front edge to $g$, the distance from $g$ to the body back edge, the lateral offset, the yaw, the body length, and the depth of $g$ beyond the board front. The physics $\xi$ is not an input but is randomized in the training data, so $f_\phi$ approximates success averaged over $\xi$. Under belief $b$,
\begin{align}
P(S{=}1\mid g,b)&=\frac{1}{N}\sum_{i=1}^{N} f_\phi\bigl(z(\theta_i,g)\bigr),\\
g^*(b)&=\arg\max_{g\in G} P(S{=}1\mid g,b),
\end{align}
where $G$ is a set of points every 1\,mm along the mean part axis. In words, the robot predicts the success of each grasp point for every candidate, averages the predictions, and grasps at the point with the highest average (Fig.~\ref{fig:example}(f)).

\subsection{Touch observation model and update}\label{sec:obs}
For candidate $\theta$, let $a$ and $c$ be the axial and lateral coordinates of the touch point $u$. Because the finger is wider than a point, its pad reaches the body from 11\,mm in front of the body front edge to 12\,mm past the back edge. The outcome is therefore \textsc{hit} if
\begin{equation}
\ell_f-11\,\text{mm}\le a<\ell_f+\ell_b+12\,\text{mm}\quad\text{and}\quad |c|\le W/2+3\,\text{mm},
\end{equation}
and \textsc{no-hit} otherwise. On the part with a box, a touch over the box, with the same margins, is also a \textsc{hit}. The two ends of the range of $a$, where the outcome changes between \textsc{hit} and \textsc{no-hit} along the part axis, agree within 3\,mm with touches on a part of known shape (Appendix~\ref{app:sensing}). At the ends of the ranges of $a$ and $c$, the probability of \textsc{hit} changes smoothly, following a 1\,mm sigmoid. For every candidate, we also leave at least a 1\% chance of the opposite outcome (we mix the outcome probabilities with a uniform distribution, weight $\epsilon=0.02$). This keeps a single misread touch from removing the correct candidate. After a touch, the particles are reweighted by $P(o\mid u,\theta_i)$, resampled, and slightly perturbed (Fig.~\ref{fig:example}(a)--(c)). For the four outcomes in Sec.~\ref{sec:obsres}, \textsc{hit} is split by whether the fingertip center or another part of the finger hit the body, and \textsc{no-hit} by whether the finger landed on the flange or not (Appendix~\ref{app:obs4}).

\subsection{Choosing where to touch}\label{sec:touchsel}
For each candidate touch point $u$, the robot looks ahead: it computes the probability of each outcome and, for each outcome, the best grasp success after updating the belief. It then picks
\begin{equation}
u^*=\arg\max_{u\in U}\sum_{o} P(o\mid u,b)\,\max_{g\in G} P(S{=}1\mid g,b_{u,o}),
\label{eq:voi}
\end{equation}
where $U$ is a set of points every 3\,mm along the mean axis, and $b_{u,o}$ is the belief after observing $o$ at $u$. The success of every candidate at every grasp point is computed once, and each $b_{u,o}$ only changes the weights of the candidates, so the lookahead is cheap.

\textbf{Compared rules.} \Unc{} touches where the shape is most uncertain. With $p(u)$ as the fraction of particles whose body lies under $u$, it touches where $p(u)(1-p(u))$ is largest. This applies the rule of Act-VH~\cite{rustler2022actvh} to our problem: touch where the candidates differ most on whether the object is there. On the part with a box, $p(u)$ also counts the box. In Act-VH, a touch gives the position of the contact, so even a touch that is sure to hit adds a point on the shape. Here a touch gives only hit or no-hit, so a touch that is sure to hit tells almost nothing.

\HitUnc{} considers only Condition 1. We made it to test whether Condition 2 is needed. It touches where it is hardest to predict whether the finger will hit, not whether the body lies directly under the point. The two differ because the finger is wide and can hit the body even when the body is not directly under it. With $q(u)$ as the probability of \textsc{hit} under the observation model of Sec.~\ref{sec:obs}, averaged over the particles, it touches where $q(u)(1-q(u))$ is largest.

\begin{figure*}[t]
\centering
\includegraphics[width=\textwidth]{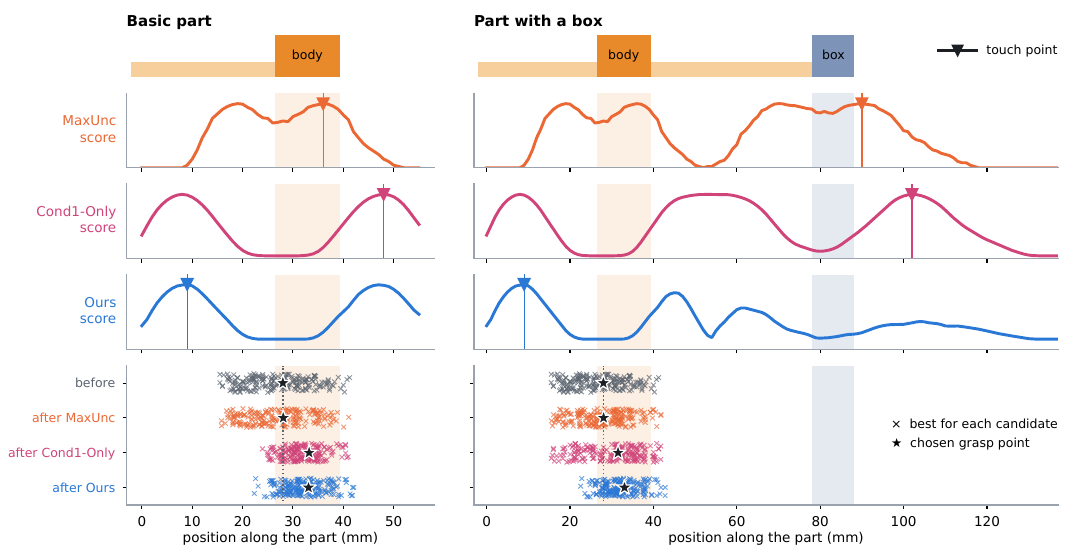}
\caption{Where each rule touches first, and how the touch moves the grasp point (layout 56, without and with a box). The shaded areas show the true body and box. Top three rows: the score that each rule computes before touching; it touches where its score is highest. The score is $p(1-p)$ for \Unc{}, $q(1-q)$ for \HitUnc{}, and the expected success of the best grasp after the touch for \Ours{}. Heights cannot be compared between rules, and the axis of \Ours{} does not start at zero. With the box, \HitUnc{} has three peaks of the same height, because it does not consider which touch helps the grasp. Bottom row: where to grasp, before and after one touch. Each cross is the best grasp point if that candidate were the true shape, and the star is the point chosen by averaging over the candidates. \Unc{} touches where the finger is almost sure to hit (96\% without the box, 87\% with it), so its crosses hardly change. The touch and grasp points of \Ours{} are those in Fig.~\ref{fig:example}; its crosses gather on the body. Without the box, the two peaks of \Ours{} are almost equally high and lie almost where those of \HitUnc{} are, so a touch at the point chosen by either rule gathers the crosses on the body. With the box, \HitUnc{} touches beyond the box, and the crosses stay about as spread as before.}
\label{fig:rules}
\end{figure*}

\begin{figure*}[t]
\centering
\includegraphics[width=0.95\textwidth]{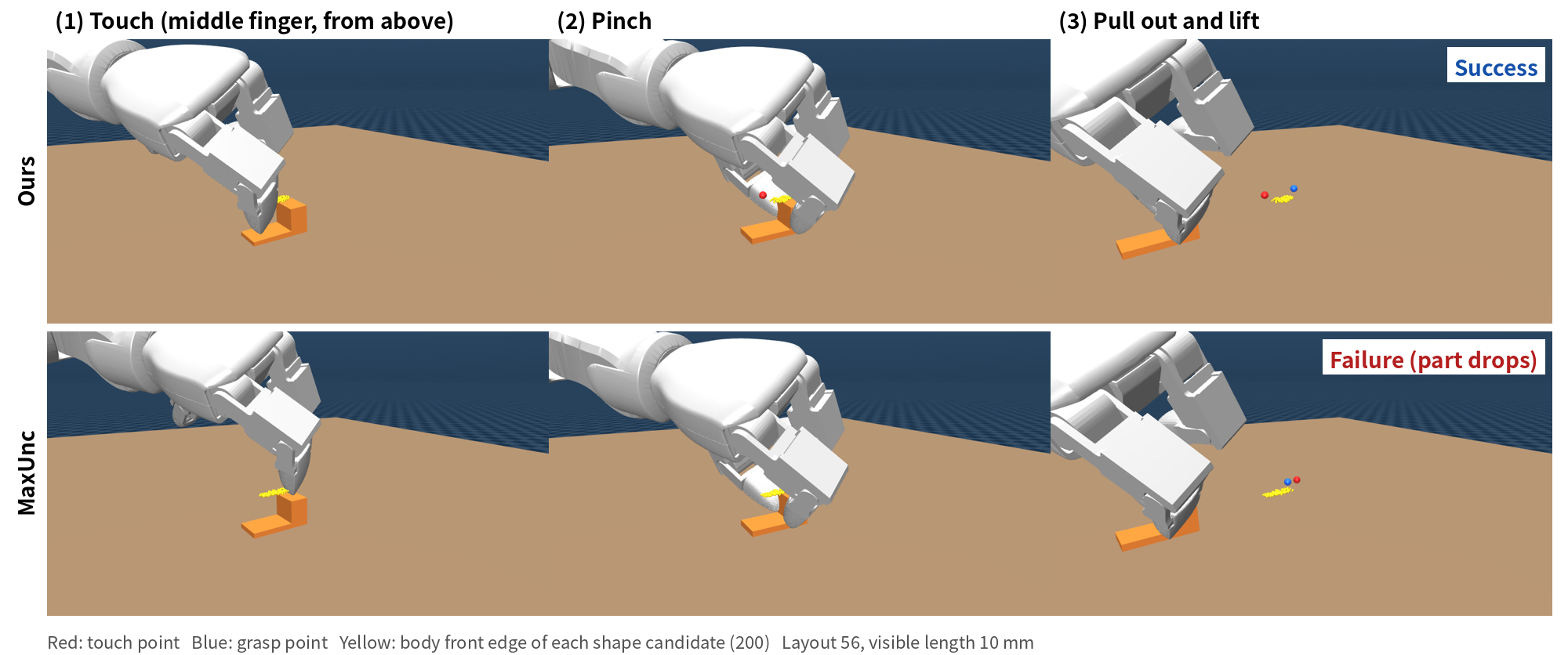}
\caption{Layout 56 ($v=10$\,mm; the body spans 28--41\,mm behind the front face). Top: \Ours{} touches 11\,mm behind the front face and lands on the flange (\textsc{no-hit}). The finger would hit a body that begins up to 11\,mm behind the touch point, so the body must begin more than about 22\,mm back. The spread of the front edge falls to 3.4\,mm, and the grasp succeeds. Bottom: \Unc{} touches 38\,mm behind the front face and hits the body. The front edge keeps a spread of 5.7\,mm (predicted success 0.71), and the grasp fails. The board is not visible in these images. Positions here are measured from the true front face; they are about 2\,mm larger than in Figs.~\ref{fig:example} and~\ref{fig:rules}, which use the estimated front face.}
\label{fig:layout56}
\end{figure*}

Fig.~\ref{fig:rules} compares what the three rules look at, and Fig.~\ref{fig:layout56} shows the grasps after the touches of \Ours{} and \Unc{} in the same layout. \Rand{} chooses a point from $U$ at random.

\Geom{} uses the same lookahead (\ref{eq:voi}) and grasp choice as \Ours, but replaces the network $f_\phi$ with a \emph{distance rule}: a grasp succeeds if $g$ is at least 3.5\,mm behind the body front edge, at least 2.5\,mm before the back edge, and within 5\,mm laterally. We set these values before this work, from a few dozen preliminary grasps in the same simulator. In those grasps we moved the grasp point in 1.5\,mm steps near the edges, and we added a small margin.

\Fix{} keeps the network and the lookahead, but fixes $\ell_f$ and $\ell_b$ at the middle of their ranges (20\,mm and 16\,mm) and estimates only the pose. It does so both when matching the camera image and after each touch. It skips the depth-based body search of Sec.~\ref{sec:init}, because that search estimates the shape. \Fix{} shows what happens when a method that estimates only the pose is given an average shape instead of the true one.

\subsection{Touch motion}\label{sec:touchmotion}
The touch stops at a contact force of about 0.1\,N (the weight of 10\,g), so that it barely moves the part. The wrist keeps the grasping orientation and the thumb is raised. The middle fingertip starts 1\,cm above the body top, moves down in 1\,mm steps, and stops when the contact force exceeds 0.1\,N. After the touch, the fingertip returns to its starting height, and the arm stays under the board and moves sideways to the next touch or grasp point.

\section{Experimental Setup}\label{sec:setup}

\begin{table}[t]
\caption{Simulation setup}
\label{tab:setup}
\centering
\small
\begin{tabular}{@{}p{0.22\linewidth}p{0.72\linewidth}@{}}
\toprule
Simulator & MuJoCo~\cite{todorov2012mujoco} 3.14, 2\,ms step, elliptic friction cone, impratio 10, torsional friction on the part \\
Robot & Unitree G1 with Dex3 (3 fingers) from MuJoCo Menagerie~\cite{menagerie2022}; pelvis fixed, whole-body gravity compensation \\
Grasp & Pinch with middle finger and thumb (index curled); IK by mink~\cite{zakka2024mink} on the 7 right-arm joints \\
Shelf & Table at 0.80\,m; board 20\,cm above it (1.5\,cm thick); part front face 31\,cm ahead and 25\,cm right of the robot \\
Camera & Head D435i-like camera, 640$\times$480, 58$^\circ$ vertical field of view \\
Physics $\xi$ & Friction 0.3--1.0 (fingers and part), part mass $\pm$30\%, finger gain $\pm$20\%, drawn per layout \\
Layouts & $\ell_f,\ell_b$ uniform, yaw $\pm20^\circ$, lateral $\pm10$\,mm, $v$ cycling over 4 levels; fixed seeds shared by all rules \\
Predictor & 8,000 grasps on the true shape at random points; MLP 64$\times$64 (scikit-learn~\cite{pedregosa2011sklearn}); held-out accuracy 94\%, Brier 0.044 \\
\bottomrule
\end{tabular}
\end{table}

\begin{table}[t]
\caption{Sensor readings used by the robot and the errors assumed in simulation}
\label{tab:noise}
\centering
\footnotesize
\setlength{\tabcolsep}{3pt}
\begin{tabular}{@{}p{0.25\linewidth}p{0.32\linewidth}p{0.37\linewidth}@{}}
\toprule
Reading & Used for & Assumed error \\
\midrule
Depth image & Part yaw, table height, body front edge & Gaussian per pixel, $\sigma(z)=z^2\cdot0.08/(f b)$ ($f$: focal length in pixels, $b$: 50\,mm stereo baseline); about 1\,mm at the part (0.52\,m away) \\
Part mask (segmentation) & Matching shape candidates to the image & Shrunk or grown by 1 pixel (probability 1/3 each), then 30\% of boundary pixels flipped \\
Fingertip height & \textsc{hit} or \textsc{no-hit} & Gaussian, $\sigma=1$\,mm, drawn for each touch \\
\midrule Masks of board, robot, and table & Finding what hides the part; table height & None \\
Camera pose and focal length & Converting pixels to positions & None \\
Arm joint angles & Moving the hand; horizontal touch position & None \\
Finger contact & Stopping the touch at 0.1\,N; stopping the fingers in a grasp & None \\
\bottomrule
\end{tabular}
\end{table}

Table~\ref{tab:setup} lists the setup, and Appendix~\ref{app:setup} gives the details. Table~\ref{tab:noise} lists the sensor readings that the robot uses and the error assumed for each. We add errors to the depth image, the part mask, and the fingertip height, and treat the other readings as exact. Unless stated otherwise, a touch returns only \textsc{hit} or \textsc{no-hit}.

\textbf{Main comparison.} In each of 240 layouts, each rule (\Ours, \HitUnc, \Unc, \Rand, \Geom, \Fix) touches twice, and after each touch we record a grasp at $g^*$. All rules share the perception, the predictor, and the grasp choice, with two exceptions: \Geom{} uses the distance rule for both touching and grasping, and \Fix{} does not estimate the shape.

\textbf{Number of touches and stopping.} On the first 120 layouts, \Ours{} touches four times, and we record a grasp before touching and after each touch ($k=0,\dots,4$). From these grasps we compute three kinds of conditions: no touch (A), exactly $n$ touches (B$n$), and touching until the predicted success first reaches $\tau$ (C($\tau$), at most four touches). The touch choice does not depend on $\tau$, so this gives the same result as running each condition separately.

\textbf{Four touch outcomes.} As a reference, we rerun \Ours{} and \Unc{} on the same 240 layouts with four outcomes determined by checking in the simulator what the finger touched: \textsc{miss}, \textsc{flange}, and \textsc{body} split into fingertip center and other finger parts (Appendix~\ref{app:obs4}). This setting differs from the main one in two ways: it has more outcomes, and it checks the contact directly instead of using the height. We therefore also run hit/no-hit with direct contact checks. We use the same four outcomes to judge each touch, to update the candidates, and to look ahead. We also repeat the touch-count experiment with four outcomes.

\begin{figure}[t]
\centering
\includegraphics[width=\linewidth]{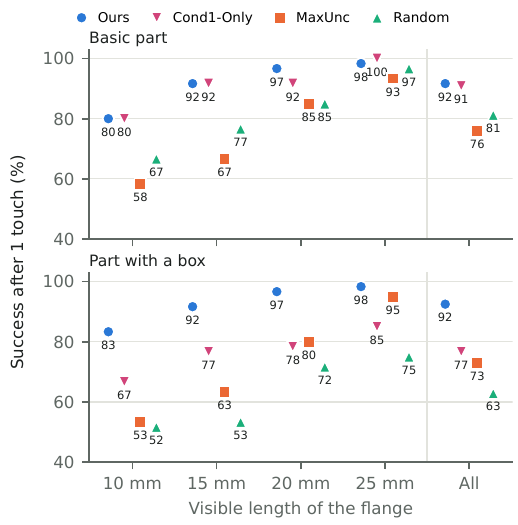}
\caption{Grasp success after one hit/no-hit touch, by visible length (240 layouts per part type, 60 per level). Top: basic part. Bottom: part with a box (Sec.~\ref{sec:box}).}
\label{fig:vis}
\end{figure}

\textbf{Part with a box.} We chose the second part type because we expected the two conditions to differ on it (Fig.~\ref{fig:shapes}(b)). Behind the body of the basic part, a low plate (25--45\,mm long) carries a box (10--30\,mm long, 60\,mm wide, 20\,mm high) that is too wide to pinch. The box is light, as if it were a hollow plastic case. Both lengths are drawn at random for each layout; the robot knows their ranges, but the camera never sees the box. The base layouts, the settings, and the success network are the same as in the main comparison. In 120 grasps at deliberately shifted points, the box changed the result of only two, so we did not retrain the network. We compare the four rules that differ in where they touch: \Ours, \HitUnc, \Unc, and \Rand. \Fix{} and \Geom{} replace one part of \Ours{} to test what the method needs, so we ran them only on the basic part.

\textbf{Recording grasps.} Each grasp runs on a copy of the simulation state, and touching continues from the original state. Grasping on a copy gives the same result as grasping without copying.

\textbf{Metrics.} The main metric is grasp success after one touch. We compare rules on the same layouts and report 95\% bootstrap confidence intervals over layouts (3,000 resamples). We also use McNemar's exact test on the discordant layouts, where only one of the two rules succeeded. For example, ``discordant 48 vs.\ 10'' means that the first rule alone succeeded in 48 layouts and the second alone in 10.

\section{Results}\label{sec:results}

\subsection{Where to touch}\label{sec:where}

\begin{table*}[t]
\caption{Touch rules with hit/no-hit touches: what each estimates and how it chooses touches, and grasp success after one and two touches (240 paired layouts). The last column is \Ours{} minus the rule after one touch, with a 95\% bootstrap CI.}
\label{tab:rules}
\centering
\small
\begin{tabular}{@{}lllllll@{}}
\toprule
Rule & Hidden shape estimated & Touch criterion & Success model & 1 touch & 2 touches & \Ours{} $-$ rule \\
\midrule
\multicolumn{7}{@{}l}{\emph{Rules that differ in where they touch}} \\
\Ours & yes & grasp (lookahead) & network & 91.7\% & 97.1\% & --- \\
\HitUnc & yes & outcome uncertainty & network & 90.8\% & 96.3\% & +0.8 [$-$2.1, +3.8] \\
\Unc & yes & shape uncertainty & network & 75.8\% & 75.8\% & +15.8 [+10.0, +21.7] \\
\Rand & yes & random & network & 81.3\% & 85.4\% & +10.4 [+5.4, +15.4] \\
\midrule
\multicolumn{7}{@{}l}{\emph{\Ours\ with one part replaced}} \\
\Fix & no (mid-range) & grasp (lookahead) & network & 78.8\% & 85.4\% & +12.9 [+7.5, +18.3] \\
\Geom & yes & grasp (lookahead) & distance rule & 90.8\% & 92.9\% & +0.8 [$-$1.7, +3.3] \\
\bottomrule
\end{tabular}
\end{table*}

\textbf{Success rates.} After one touch, grasp success was \MainOursOne{} for \Ours, \MainHitUncOne{} for \HitUnc, \MainRandOne{} for \Rand, and \MainUncOne{} for \Unc{} (Table~\ref{tab:rules}, Fig.~\ref{fig:vis}). \Ours{} was \MainDUncOnePt{} points higher than \Unc{} and \MainDRandOnePt{} points higher than \Rand, and both differences are significant. The difference from \HitUnc{} was only \MainDHitUncOnePt{} points and not significant. For this part, touching where the result is hard to predict is therefore enough to nearly match \Ours. With a second touch, \Ours{} rose to \MainOursTwo{} and \HitUnc{} to \MainHitUncTwo, but \Unc{} stayed at \MainUncTwo. Appendix~\ref{app:pairs} gives the test results.

\textbf{Why \Unc{} fails.} Fig.~\ref{fig:layout56} shows an example. From the camera, the robot knows only that the body begins somewhere behind the visible flange. \Unc{} touches where about half of the candidates have body directly under the point. But the finger also hits a body that begins up to 11\,mm behind this point or ends up to 12\,mm in front of it. Nearly every candidate therefore predicts that the finger will hit the body there. Indeed, on its first touch, \Unc{} hit the body in \MainUncHit{} of the 240 layouts. Because the hit was predictable, it says little about where the front edge is. In \MainUncSameSecond{} of layouts, \Unc{} also touched almost the same place the second time, within 2\,mm of the first. With \HitUnc, in contrast, the first touch hit the body in \MainHitUncHit{} of layouts and missed it in the rest.

\textbf{Where \Ours{} touches.} \Ours{} touches near the edges of the body. In Fig.~\ref{fig:layout56}, it touches just behind the visible region. A hit would mean that the body begins near the front, and a no-hit means that it begins farther back, so the result changes where to grasp. We measure how well the front edge is known by its spread, the standard deviation of the front-edge position over the particles. After one touch, the median spread was \MainOursSD{} for \Ours{} and \MainUncSD{} for \Unc.

\textbf{Must the shape be estimated too?} When the lengths were fixed at the middle of their ranges and only the position and yaw were estimated (\Fix), success after one touch fell to \MainFixOne, no longer significantly different from \Unc. For example, if the true flange is longer than average, the body is farther back than expected. Because the lengths are fixed, the robot can only conclude that the whole part is farther back, which contradicts the flange position seen by the camera. The gap to \Ours{} was large when much was visible (Appendix~\ref{app:pairs}).

\begin{table}[t]
\caption{Success model used to choose the touch point and the grasp point (240 paired layouts).}
\label{tab:split}
\centering
\footnotesize
\setlength{\tabcolsep}{4pt}
\begin{tabular}{@{}llcc@{}}
\toprule
Touch point & Grasp point & 1 touch & 2 touches \\
\midrule
network & network (\Ours) & \SplitNNOne & \SplitNNTwo \\
distance rule & network & \SplitTNOne & \SplitTNTwo \\
network & distance rule & \SplitNTOne & \SplitNTTwo \\
distance rule & distance rule (\Geom) & \SplitTTOne & \SplitTTTwo \\
\bottomrule
\end{tabular}
\end{table}

\textbf{Is the network needed?} With the simple distance rule instead of the network (\Geom), success after one touch was \MainGeomOne, not significantly different from \Ours{} and \MainGeomVsUncPt{} points higher than \Unc. After two touches it was \MainGeomTwo, \MainDGeomTwoPt{} points lower than \Ours. To see where this gap comes from, we swapped the model for choosing the touch point and the grasp point separately (Table~\ref{tab:split}). The grasp point made the difference: choosing it with the network gave \SplitDGraspNTwoPt--\SplitDGraspTTwoPt{} points higher success than choosing it with the distance rule. Changing how the touch point is chosen made no significant difference. The distance rule is therefore enough for choosing the touch point, but the network is better for choosing the grasp point. This holds for our shape family, where success depends mainly on the distance to the edges.

\subsection{When Condition 2 matters: part with a box}\label{sec:box}

\begin{table}[t]
\caption{Grasp success on the two part types (240 layouts each, including those in which a touch moved the part).}
\label{tab:box}
\centering
\small
\begin{tabular}{@{}lcccc@{}}
\toprule
 & \multicolumn{2}{c}{Basic part} & \multicolumn{2}{c}{Part with a box} \\
Rule & 1 touch & 2 touches & 1 touch & 2 touches \\
\midrule
\Ours & 91.7\% & 97.1\% & 92.5\% & 95.8\% \\
\HitUnc & 90.8\% & 96.3\% & 76.7\% & 77.5\% \\
\Unc & 75.8\% & 75.8\% & 72.9\% & 72.5\% \\
\Rand & 81.3\% & 85.4\% & 62.9\% & 53.8\% \\
\bottomrule
\end{tabular}
\end{table}

\textbf{Success rates.} On the part with a box, success after one touch was \BoxOursOne{} for \Ours, but only \BoxHitUncOne{} for \HitUnc{} and \BoxUncOne{} for \Unc{} (Table~\ref{tab:box}). \Ours{} was \BoxDHitUncOnePt{} points higher than \HitUnc{} and \BoxDUncOnePt{} points higher than \Unc, and both differences are significant. \Ours{} was ahead of \HitUnc{} at every visible length (Fig.~\ref{fig:vis}). \HitUnc{} and \Unc{} did not differ significantly. On this part, considering only Condition 1 therefore gave no significant gain over \Unc.

\begin{figure}[t]
\centering
\includegraphics[width=\linewidth]{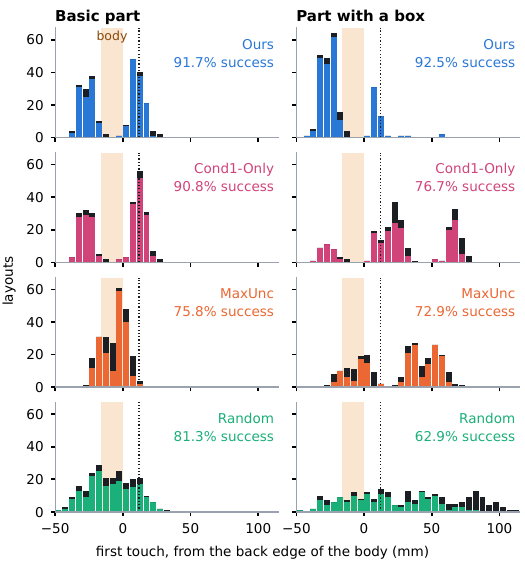}
\caption{First touch positions in all 240 layouts of each part type, measured along the part from the back edge of the body. Black: layouts in which the grasp after the touch failed. The shaded area is the body at its mean length (16\,mm). Beyond the dotted line (12\,mm), the finger can no longer hit the body. On the basic part, \Ours{} and \HitUnc{} touch nearly the same places. With the box, \HitUnc{} often touches far behind the body, while \Ours{} rarely does.}
\label{fig:touchhist}
\end{figure}

\textbf{Why the rules differ.} The gap probably comes from where the rules touched (Fig.~\ref{fig:touchhist}). The edges of the box are also places where the result cannot be predicted. \HitUnc{} aimed its first touch more than 12\,mm behind the back edge of the body, where the finger can no longer hit the body, in \BoxHitUncFar{} of layouts. \Ours{} did so in only \BoxOursFar{} of layouts. Of the \BoxHitUncFail{} layouts in which \HitUnc{} failed to grasp the part, \BoxHitUncFailFar{} had such a first touch. After one touch, the median spread of the body front edge was also larger for \HitUnc{} (\BoxHitUncSD) than for \Ours{} (\BoxOursSD).

\textbf{Effect of part motion.} Motion of the part during the touch does not explain the gap after one touch. In the \BoxStillN{} layouts where the first touch moved the part by at most 1\,mm under both rules, success was still \BoxStillOurs{} for \Ours{} and \BoxStillHitUnc{} for \HitUnc. Motion does account for part of the gap after two touches and part of the failures of \Rand{} (Appendix~\ref{app:pairs}).

\subsection{How many touches, and when to stop}\label{sec:count}

\begin{table}[t]
\caption{Number of touches and stopping with hit/no-hit touches (120 layouts)}
\label{tab:count}
\centering
\small
\begin{tabular}{@{}lccc@{}}
\toprule
Condition & Success & Touches & By $v$ = 10/15/20/25\,mm \\
\midrule
A: no touch & 71.7\% & 0.00 & 53 / 60 / 77 / 97\% \\
B1: 1 touch & 92.5\% & 1.00 & 77 / 93 / 100 / 100\% \\
B2: 2 touches & 96.7\% & 2.00 & 93 / 97 / 100 / 97\% \\
B3: 3 touches & 97.5\% & 3.00 & 97 / 100 / 97 / 97\% \\
B4: 4 touches & 95.8\% & 4.00 & 97 / 100 / 93 / 93\% \\
C(0.8) & 90.8\% & 0.85 & 87 / 93 / 90 / 93\% \\
C(0.85) & 93.3\% & 1.07 & 90 / 93 / 97 / 93\% \\
C(0.9) & 94.2\% & 1.43 & 90 / 97 / 97 / 93\% \\
C(0.95) & 95.0\% & 1.94 & 93 / 100 / 93 / 93\% \\
\bottomrule
\end{tabular}
\end{table}

The results in this and the following sections are for the basic part. Without touching, success was \MainCountA, and only \MainCountAVisTen{} at $v=10$\,mm (Table~\ref{tab:count}). One touch raised it to \MainCountBone, and two touches to \MainCountBtwo. At $v=10$\,mm (30 layouts), the second touch still helped (from \MainCountBoneVisTen{} to \MainCountBtwoVisTen), whereas with 20\,mm or more visible, one touch was almost always enough.

\textbf{Stopping on predicted success.} A threshold on predicted success did not reliably add a second touch where one was needed, namely when little was visible. C(0.85) reached \MainCountCEightFive{} with \MainCountCEightFiveTouches{} touches on average. This was not significantly different from always touching once. The reason is that the predicted success was higher than the actual rate. After one touch at $v=10$\,mm, the predicted success averaged \MainTenPredOne, but the observed rate was \MainTenObsOne, so the threshold often stopped where a second touch was needed.

\textbf{Stopping on the spread of the front edge.} A more direct signal is how much the front-edge position varies across the candidates (the spread defined in Sec.~\ref{sec:where}), because this position decides the grasp. Neither signal can detect an error that all candidates share.

\begin{table}[t]
\caption{Stopping rules for \Ours{} with hit/no-hit touches: success (mean touches). The spread threshold was chosen on layouts 0--119 and checked on layouts 120--239 (at most two touches each) and on 120 additional layouts 240--359 (at most four). All rules here touch at least once, whereas C(0.9) in Table~\ref{tab:count} may not touch at all.}
\label{tab:stop}
\centering
\footnotesize
\setlength{\tabcolsep}{3pt}
\begin{tabular}{@{}p{0.34\linewidth}ccc@{}}
\toprule
Rule & 0--119 & 120--239 & 240--359 \\
\midrule
Always one touch & 92.5\% (1.00) & 90.8\% (1.00) & 91.7\% (1.00) \\
Always two touches & 96.7\% (2.00) & 97.5\% (2.00) & 96.7\% (2.00) \\
Again while predicted success $<0.9$ & 95.8\% (1.34) & 95.8\% (1.38) & 98.3\% (1.75) \\
Again while front-edge spread $\ge3$\,mm & 97.5\% (1.53) & 97.5\% (1.49) & 97.5\% (1.68) \\
\bottomrule
\end{tabular}
\end{table}

We therefore also tested a rule that touches again while this spread is 3\,mm or more. We chose this threshold on layouts 0--119 and checked it on two sets that were not used to choose it (layouts 120--239 and the additional layouts 240--359, Table~\ref{tab:stop}). Success was 97.5\% on all three sets, with 1.5 to 1.7 touches on average. This is about the same success as always touching twice, with fewer touches. With the threshold on predicted success, the success rate varied across the sets, from 95.8\% to 98.3\%. However, three sets are too few to show which rule is better in general. Touching more than twice made no significant difference: on the 120 additional layouts, success was \HoldBtwo{} with always two touches, \HoldBthree{} with three, and \HoldBfour{} with four (against two, McNemar $p=1.000$ and $p=0.453$). The spread threshold depends on the graspable span of the part (at least 6\,mm here), so it must be set for each part family.

\subsection{Height error and four outcomes}\label{sec:obsres}

\begin{table}[t]
\caption{Effect of how the touch outcome is determined, used both in the simulated observation and in the belief update (240 paired layouts). Success after one and two touches; last column: \Ours{} minus \Unc{} after one touch.}
\label{tab:obs}
\centering
\footnotesize
\setlength{\tabcolsep}{3pt}
\begin{tabular}{@{}p{0.28\linewidth}ccccl@{}}
\toprule
Outcomes & \multicolumn{2}{c}{\Ours} & \multicolumn{2}{c}{\Unc} & Difference \\
 & 1 & 2 & 1 & 2 & (1 touch) \\
\midrule
Hit/no-hit, fingertip height, 1\,mm reading error (main) & 91.7\% & 97.1\% & 75.8\% & 75.8\% & +15.8 [+10.0, +21.7] \\
Hit/no-hit, fingertip height, exact & 91.7\% & 97.1\% & 75.8\% & 75.8\% & +15.8 [+10.0, +21.7] \\
Hit/no-hit, contact checked in the simulator & 89.6\% & 93.3\% & 75.0\% & 75.0\% & +14.6 [+8.8, +20.4] \\
Four outcomes, contact checked in the simulator (reference) & 95.4\% & 95.0\% & 88.8\% & 91.7\% & +6.7 [+2.1, +11.3] \\
\bottomrule
\end{tabular}
\end{table}

\textbf{Ways compared.} Table~\ref{tab:obs} reruns \Ours{} and \Unc{} with other ways of determining the touch outcome. The main setting decides hit or no-hit from the fingertip height with a 1\,mm error. We compare it with the exact height, and with two ways that check directly in the simulator what the finger touched: hit/no-hit, and four outcomes. 

\textbf{Height error.} The height error flipped the outcome of \NoiseFlips{} of \HeightTouches{} touches by \Ours, all at touch points near where the outcome changes, but every grasp still succeeded or failed as it did without the error.

\textbf{Four outcomes.} The four reference outcomes tell whether the fingertip center or the finger pad hit the body, and whether a no-hit was on the flange or the table. With direct contact checks in both cases, four outcomes raised the success of \Ours{} from \GeoOursOne{} to \RichOursOne{} after one touch and from \GeoOursTwo{} to \RichOursTwo{} after two. The main setting, which uses the height, reached \MainOursTwo{} after two touches, probably because the height agrees better with the estimator's model than direct contact checks do (Appendix~\ref{app:sensing}). On the first 120 layouts, where we allowed up to four touches, success with four outcomes was \RichCountBone{} after one touch and did not rise with more touches. 

\textbf{Why four outcomes help.} These outcomes tell three positions of the finger relative to the edge instead of two: off the body, pad on the edge, or fingertip center on the body. One four-outcome touch therefore comes close to the success of two hit/no-hit touches. \Unc{} rose from \GeoUncOne{} to \RichUncOne{} after one touch. Where \Unc{} touches, the finger hits almost every time, so hit or no-hit tells almost nothing. Whether the fingertip center or the pad made contact, however, tells whether an edge is near. In short, richer outcomes helped both rules after one touch, but they helped \Unc{} much more.

\subsection{Calibration}

\begin{figure}[t]
\centering
\includegraphics[width=0.95\linewidth]{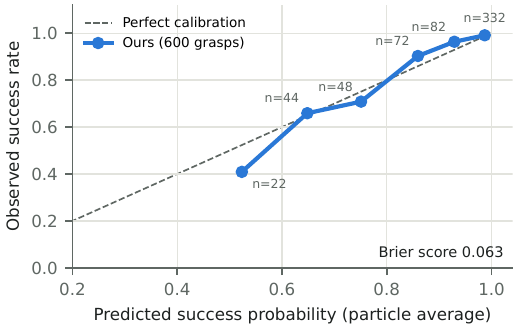}
\caption{Calibration of the success probability averaged over particles, with hit/no-hit touches (120 layouts $\times$ 5 time points = 600 grasps).}
\label{fig:calib}
\end{figure}

A success probability is calibrated if, for example, grasps predicted at 0.9 succeed about 90\% of the time. The averaged success probability roughly tracked the observed success rate (Fig.~\ref{fig:calib}), with a Brier score (mean squared error of the predicted probability; lower is better) of \MainBrier. Predictions of 0.9 or higher made up \MainCalibHiShare{} of grasps, and \MainCalibHiObs{} of them succeeded. Predictions below 0.6 (\MainCalibLoN{} grasps) were too high, with only \MainCalibLoObs{} succeeding, and so was the prediction after one touch at $v=10$\,mm (Sec.~\ref{sec:count}). On held-out data from the training distribution, the Brier score is 0.044.

\section{Discussion and Limitations}\label{sec:disc}

\textbf{What a touch must tell.} To grasp a hidden section, the robot needs its location, not the whole shape. For our parts, success depends mainly on where the body front edge is, because the grasp point must be at least 3.5\,mm behind it and 2.5\,mm before the back edge. The three rules differ in what they try to learn. \Unc{} asks where the shape is unknown, and its wide finger then hits almost regardless of the answer. \HitUnc{} asks any question whose answer it cannot predict. On the basic part, these questions are all about the edges of the body, so this was enough. On the part with a box, many of them were about the box. \Ours{} prefers questions whose answer changes where to grasp, so it rarely touched toward the box. In practice, a robot can start with Condition 1 (touch where the result is unpredictable), which needs no model of grasp success, and add Condition 2 (touch where the result narrows down the graspable section) when the part has other sections with uncertain positions. \Ours{} performed well on both parts without being told which case applied.

\textbf{How rich the touch must be.} If the touch also tells which part of the finger made contact, each touch says more about the edge, and even \Unc{} improves. But a touch sensor does not need to reconstruct the shape in detail; its outcome only needs to tell where to grasp. Our rule needs only the probability of each outcome for each shape candidate, so it can also be applied to sensors that return other outcomes than hit or no-hit.

\textbf{Why not choose the grasp point from the image?} A vision-language model can be asked where to pinch. However, the body is usually hidden by the board, so the image gives little information about where to pinch. We tested this on separate layouts with two basic parts each (120 trials, Appendix~\ref{app:vlm}). SmolVLM chose grasp points that succeeded at best \VlmPtLargeInformed{} of the time. On the same trials, the learned predictor reached \MainVlmNoTouch{} without touching, and \Ours{} reached \MainVlmTouch{} after one touch. This tests only two small models without training. The learned predictor also uses only the camera when it does not touch, so part of the gap comes from the model, not from the image.

\textbf{Why few touches are enough.} The order of the part's sections (flange in front, body behind) is known, and the unknown range is short. Once the camera fixes the position and yaw, the main unknown is the body front edge, within about 20\,mm. The graspable span inside the body is at least 6\,mm, so one four-outcome touch or two hit/no-hit touches can place the grasp inside it. Parts of unknown type, or with longer unknown ranges, may need more touches.

\textbf{Touching moves the part.} The estimator assumes that the part does not move. On the basic part, a whole touch moved it only slightly: by a median of \MainTouchMovedMedian{} and at most \MainTouchMovedTotal. On the part with a box, touches near the back end of the box sometimes moved it by more than 2\,mm (Appendix~\ref{app:pairs}).

\textbf{Limitations.} First, all results come from simulation, and we have not tested the method on hardware. How far in front of the body edge the finger already hits, and how far behind the edge the robot must pinch to lift the part, depend on the finger shape and on the contact between the finger and the part. These distances may therefore differ on hardware and may need to be measured again. We also varied the friction coefficient from 0.3 to 1.0, but real friction may lie outside this range. Second, we tested only two part types, and we chose the second one because we expected the rules to differ on it. The results show that Condition 2 can matter, not how often it does. For both, the shape type and the ranges of the unknown lengths are known, and the candidates are drawn from the same ranges as the true parts. We have not tested grasp success when these ranges are wrong. Other part types need candidates from a CAD-based family or from neural shape completion~\cite{rustler2022actvh,rustler2026shapegrasp}, although the touch rule itself does not depend on how the candidates are made. Third, we read the fingertip height in simulation with a Gaussian error of 1\,mm. On hardware, errors from joint encoders, link bending, and the table-height estimate may be larger or biased, which would shift the points where the outcome changes. We also assume no error in the camera pose, the horizontal fingertip position, or the contact force (Table~\ref{tab:noise}).

Fourth, \Unc{} is our re-implementation of the Act-VH rule for this problem, not the original method. The original also uses the contact position, which our touches do not give. Fifth, touch points lie on a single line along the part axis. Sixth, the hand path and finger opening are scripted, using fixed waypoints solved by inverse kinematics. Learning and inference decide only the touch and grasp points, so all rules share the same hand motion. We do not plan paths around the board or nearby objects.

\section{Conclusion}

We asked whether a robot can locate the graspable section of a part whose back is hidden by a shelf board, just by lightly touching the part from above with one finger. Each touch tells only whether there is a tall section of the part around that point. In simulation, this was enough to grasp the part with a high success rate when the touch point met two conditions: the robot could not predict the result before touching, and the result narrowed down where the graspable section was. On a part with a flange and a graspable body, touching where the shape is most uncertain gave \MainUncOne{} after one touch, because the finger almost always hit the body. Touching where the result was hardest to predict gave \MainHitUncOne, about the same as our rule (\MainOursOne). On a part with an additional box that cannot be grasped, an unpredictable result alone was not enough (\BoxHitUncOne), whereas our rule, which also considers the grasp, reached \BoxOursOne.

Our main lesson is this: to grasp a partly hidden part, the robot does not need to know the whole shape. It should touch where it cannot predict the result and where the result tells where to grasp. Four tasks remain for future work: testing on hardware, trying more part types, studying parts whose lengths fall outside the assumed ranges, and estimating how the part moves when touched.

\section*{Acknowledgment}
The author used Claude (Anthropic) to implement the code, run the simulation experiments, produce the figures, and draft and translate the text. The author set the problem, chose the method and the comparisons, interpreted the results, and reviewed and edited all content, and takes full responsibility for it.

\bibliographystyle{IEEEtran}
\bibliography{refs}

\appendices

\section{Setup details}\label{app:setup}

\textbf{Scene.} We take the G1 model with Dex3 hands from MuJoCo Menagerie~\cite{menagerie2022} at commit \texttt{c96a32d}. The pelvis is fixed to the world, gravity compensation is applied to the whole body, and the left arm is moved away from the table. The head camera follows the D435i mount in the Unitree URDF: it points about 48$^\circ$ down, with a vertical field of view of 58$^\circ$. The part is one rigid body made of two boxes (density 600\,kg/m$^3$), with the flange box overlapping the body by 1\,mm. Torsional friction is enabled with \texttt{condim}=4.

\textbf{Visibility.} For a visible length $v$, we place the board front so that a ray from the head camera through the lower front edge of the board meets the flange top $v$ behind the part's front face.

\textbf{Grasp motion.} The wrist is rolled $-60^\circ$, pitched $10^\circ$, and turned $-55^\circ$ about the vertical axis, which makes the pinch axis almost lateral. Without a previous touch, the hand enters horizontally from 10\,cm in front of the board, 20\,mm above the grasp point, and then moves down. After a touch, the hand moves under the board to above the grasp point without going lower than its current height. The thumb and middle finger close separately, and each stops at contact; once both touch the part, both close a further fixed amount over 0.3\,s. The hand then raises the part by 1\,cm, pulls it out to 10\,cm in front of the board, lifts it to 6\,cm above the grasp height, and holds it for 2\,s.

Near and under the board, the hand moves along straight lines split into waypoints: 15 by default, one per 1\,mm step when the finger moves down to touch, and 12 when it lifts. Each waypoint is solved by mink~\cite{zakka2024mink}, and joint targets are interpolated linearly in time. In free space (the approach in front of the board and changes of wrist orientation), inverse kinematics is solved once and the joints are interpolated.

\textbf{Physics randomization.} For each layout we draw three values. The friction coefficient $\mu\sim U[0.3,1.0]$ is set on the fingers and the part (MuJoCo uses the larger of the two contacting values). The part mass and inertia are scaled by $U[0.7,1.3]$, and the position gains of the hand actuators by $U[0.8,1.2]$. After changing the mass, we recompute MuJoCo's derived constants.

\textbf{Camera model.} Segmentation starts from the simulator's ground truth. We shrink or grow the mask by one pixel (probability 1/3 each; otherwise unchanged) and then flip 30\% of the boundary pixels. Depth noise follows the D435i model $\sigma(z)=z^2\cdot0.08/(f b)$ with baseline $b=50$\,mm.

\textbf{Camera initialization.} \emph{Yaw}: We take depth points 1.5--7\,mm above the table, split them into 2\,mm lateral strips, and fit a line to the nearest point in each strip (5th percentile). \emph{Position}: For each candidate, we project the flange and body boxes into the image and remove what the board and robot hide, which gives the region that should be visible. We compare it with the observed mask, ignoring a one-pixel boundary. The mismatch $e$ is the number of pixels that disagree divided by the number of observed part pixels. Candidates are weighted by $\exp(-(e-e_{\min})/T)$, where $e_{\min}$ is the smallest mismatch and $T=0.05$. \emph{Body}: If some depth points are higher than 10\,mm, we set $\ell_f$ from the nearest such point along the axis (30th percentile). Otherwise, we resample $\ell_f$ uniformly within the range where the board hides a point 10\,mm high. $\ell_b$ keeps its prior.

\textbf{Particle filter.} We draw 3,000 candidates from a prior centered on the nominal part position in Table~\ref{tab:setup}. The layouts vary around this position in yaw and lateral offset, but not in distance from the robot. The front-face position is $\mathcal{N}(\text{prior},\,(30\,\text{mm})^2)$ in depth and $\mathcal{N}(\text{prior},\,(15\,\text{mm})^2)$ laterally, and the yaw is $\mathcal{N}(\hat\psi,\,(3.5^\circ)^2)$ around the depth-based estimate. The lengths are $\ell_f\sim U[10,30]$\,mm and $\ell_b\sim U[12,20]$\,mm. We draw 200 particles and perturb them slightly (0.5\,mm, 1$^\circ$). After each touch, we resample them with a smaller perturbation (0.3\,mm, 0.5$^\circ$). Grasp points lie every 1\,mm and touch points every 3\,mm, from 0 to 55\,mm behind the mean front face.

\textbf{Part with a box.} The plate and the box have the lengths given in Sec.~\ref{sec:setup}. The box has a density of 60\,kg/m$^3$, one tenth of the rest of the part. Each particle has two more values, the lengths of the plate and the box, drawn uniformly from their ranges and updated by the touches like the other lengths. In the observation model, the box gives a \textsc{hit} over the same 11\,mm in front and 12\,mm behind as the body, and touch points extend to 137\,mm so that they cover the whole part. Grasp points still extend to 55\,mm. The network does not see the box. The plan written before the experiment is \texttt{results/box/PLAN.md} in the repository. On the basic part, \HitUnc{} was added after the other rules had been run.

\textbf{Predictor training.} Each of the 8,000 training grasps draws a layout as above and pinches the true shape at axial position $a\sim U[\ell_f-6\,\text{mm},\ \ell_f+\ell_b+4\,\text{mm}]$, with lateral offset $U[-8,8]$\,mm and height error $\mathcal{N}(0,(1\,\text{mm})^2)$. Overall, 48\% of these grasps succeeded. The MLP has two hidden layers of 64 units ($\alpha=10^{-3}$, early stopping), and its features are in millimeters and degrees and are standardized. Trained on the first 80\% and tested on the last 20\% (1,600 grasps), it reached an accuracy of 0.943 and a Brier score of 0.044. The released model is retrained on all 8,000 grasps.

\section{Four touch outcomes}\label{app:obs4}
Sec.~\ref{sec:obsres} uses four outcomes as a reference: \textsc{miss}, \textsc{body-center} (the fingertip center hit the body), \textsc{body-other} (another part of the finger, mostly the pad, hit the body), and \textsc{flange}. Let $d_f=a-\ell_f$ and $d_b=a-\ell_f-\ell_b$. The outcome is \textsc{flange} for $a\ge0$ and $d_f<-11$\,mm; \textsc{body-other} for $-11\le d_f<-3$\,mm; \textsc{body-center} for $d_f\ge-3$\,mm and $d_b<2$\,mm; \textsc{body-other} for $2\le d_b<12$\,mm; and \textsc{miss} otherwise or when the lateral offset exceeds $W/2+3$\,mm. These outcomes are determined by checking in the simulator what the finger touched, not from the fingertip height; in the simulator, \textsc{body-center} means a body contact within 4\,mm of the fingertip center.

\section{Telling the touch outcomes apart}\label{app:sensing}
Table~\ref{tab:sweep} shows touches on a part of known shape (flange 20\,mm, body 16\,mm, $v=15$\,mm), every 2\,mm along its axis.

\textbf{Threshold.} A touch counts as \textsc{hit} if the fingertip stops 5.5\,mm or more above the table. The fingertip stops at 3.4\,mm on the flange and at 7.5\,mm or higher when it meets the body from the front, so the threshold is about 2\,mm from both.

\textbf{Where the outcome changes.} The estimator assumes a hit from 11\,mm before the front edge of the body to 12\,mm past its back edge. In the simulated touches, the outcome changed 12--14\,mm before the front edge and about 12\,mm past the back edge, within 3\,mm of the assumed positions.

\textbf{Compared with checking the contact directly.} In simulation, we can also check directly whether the finger touched the body. However, this counts even a pad that only grazes the back edge as a hit. The hit range then extends to about 14\,mm past the edge and no longer matches the 12\,mm assumed in the estimator. With this check, \Ours{} reached \GeoOursOne{} after one touch and \GeoOursTwo{} after two. After two touches, using the height gave higher success (\GeoGainOursTwo).

\begin{table}[h]
\caption{Touch outcome, contact height, and fingertip height at contact (or on the table for a miss) along the part axis}
\label{tab:sweep}
\centering
\footnotesize
\setlength{\tabcolsep}{3pt}
\begin{tabular}{@{}p{0.34\linewidth}lcc@{}}
\toprule
Touch position & Outcome & Contact & Fingertip \\
\midrule
0--6\,mm from the front face & \textsc{flange} & 3.7--3.8\,mm & 3.4\,mm \\
12--6\,mm before the body front edge & \textsc{body-other} & 19.6--19.9\,mm & 7.5--17.5\,mm \\
4\,mm before front edge to 2\,mm past back edge & \textsc{body-center} & 19.7--19.8\,mm & 18.5--19.6\,mm \\
4--14\,mm past the back edge & \textsc{body-other} & 19.7--19.9\,mm & 16.5--2.3\,mm \\
16\,mm or more past the back edge & \textsc{miss} & --- & 1.3\,mm \\
\bottomrule
\end{tabular}
\end{table}

\section{Choosing the grasp point with a vision-language model}\label{app:vlm}
We asked SmolVLM~\cite{marafioti2025smolvlm} to choose the grasp point, without any training. We used 60 layouts with two parts each, 120 trials in all. The two parts differ in color and hidden size and lie 10\,cm apart under the board, and which part to grasp is given. Hidden sizes are drawn from the predictor's training ranges, and other settings are as in Sec.~\ref{sec:setup}. All conditions start from the same observation, and each grasp runs on a copy of the simulation state. Six candidate points A--F are drawn on the head-camera image, 8 to 48\,mm behind the estimated front face, every 8\,mm, and the model answers with one letter.

\begin{table}[h]
\caption{Choosing the grasp point (\VlmPtN{} trials)}
\label{tab:vlm}
\centering
\small
\begin{tabular}{@{}lc@{}}
\toprule
Grasp point chosen by & Success \\
\midrule
SmolVLM-500M, no part knowledge & \VlmPtSmallBasic \\
SmolVLM-2.2B, no part knowledge & \VlmPtLargeBasic \\
SmolVLM-500M, length ranges given in text & \VlmPtSmallInformed \\
SmolVLM-2.2B, length ranges given in text & \VlmPtLargeInformed \\
Learned predictor, no touch & \MainVlmNoTouch \\
Ours, one hit/no-hit touch & \MainVlmTouch \\
\bottomrule
\end{tabular}
\end{table}

Without knowledge of the part, SmolVLM-500M answered only A or F and SmolVLM-2.2B only F, so almost no part was lifted. We then gave the flange and body length ranges, the candidate distances, and the required margin in text, and the models chose middle points. But SmolVLM-2.2B answered only C or D, which is about as good as always choosing C (\VlmPtAlwaysC) or D (\VlmPtAlwaysD). The learned predictor uses the same camera estimate, and the predictor minus SmolVLM-2.2B was \VlmPtPredVsLarge. One hit/no-hit touch raised success further; compared with the predictor without touching, the difference was \MainVlmDiff. Both prompts are in \texttt{run\_vlm\_point.py}.

\section{Test results and details of the comparisons}\label{app:pairs}
\begin{table}[t]
\caption{Paired comparisons behind Sec.~\ref{sec:results} (240 layouts; 120 for when to stop): difference in success (points) with 95\% bootstrap CI, number of layouts where only the first or only the second succeeded, and exact McNemar $p$. $k$: number of touches; net.: network; rule: distance rule.}
\label{tab:pairs}
\centering
\footnotesize
\setlength{\tabcolsep}{1.8pt}
\begin{tabular}{@{}lcccc@{}}
\toprule
Comparison & $k$ & Difference & Only one & $p$ \\
\midrule
\multicolumn{5}{@{}l}{\emph{Basic part (Sec.~\ref{sec:where})}} \\
\Ours{} $-$ \Unc & 1 & +15.8 [+10.0, +21.7] & 48 / 10 & $<0.001$ \\
\Ours{} $-$ \Rand & 1 & +10.4 [+5.4, +15.4] & 33 / 8 & $<0.001$ \\
\Ours{} $-$ \HitUnc & 1 & +0.8 [$-$2.1, +3.8] & 7 / 5 & $0.774$ \\
\Ours{} $-$ \HitUnc & 2 & +0.8 [$-$1.3, +3.3] & 5 / 3 & $0.727$ \\
\HitUnc{} $-$ \Unc & 1 & +15.0 [+8.8, +21.3] & 50 / 14 & $<0.001$ \\
\midrule
\Ours{} $-$ \Fix & 1 & +12.9 [+7.5, +18.3] & 40 / 9 & $<0.001$ \\
\Fix{} $-$ \Unc & 1 & +2.9 [$-$3.8, +9.2] & 36 / 29 & $0.457$ \\
\midrule
\Ours{} $-$ \Geom & 1 & +0.8 [$-$1.7, +3.3] & 6 / 4 & $0.754$ \\
\Ours{} $-$ \Geom & 2 & +4.2 [+1.3, +7.1] & 12 / 2 & $0.013$ \\
\Geom{} $-$ \Unc & 1 & +15.0 [+8.8, +20.8] & 49 / 13 & $<0.001$ \\
\midrule
Grasp: net. $-$ rule (touch: rule) & 2 & +4.6 [+2.1, +7.5] & 11 / 0 & $<0.001$ \\
Grasp: net. $-$ rule (touch: net.) & 2 & +2.9 [+1.3, +5.4] & 7 / 0 & $0.016$ \\
Touch: net. $-$ rule (grasp: net.) & 2 & $-$0.4 [$-$2.1, +1.3] & 2 / 3 & $1.000$ \\
Touch: net. $-$ rule (grasp: rule) & 2 & +1.3 [$-$1.3, +3.8] & 7 / 4 & $0.549$ \\
\midrule
\multicolumn{5}{@{}l}{\emph{Part with a box (Sec.~\ref{sec:box})}} \\
\Ours{} $-$ \HitUnc & 1 & +15.8 [+10.8, +21.3] & 43 / 5 & $<0.001$ \\
\Ours{} $-$ \HitUnc & 2 & +18.3 [+12.9, +23.8] & 48 / 4 & $<0.001$ \\
\Ours{} $-$ \Unc & 1 & +19.6 [+13.8, +25.4] & 53 / 6 & $<0.001$ \\
\HitUnc{} $-$ \Unc & 1 & +3.8 [$-$2.5, +9.6] & 32 / 23 & $0.281$ \\
\midrule
\multicolumn{5}{@{}l}{\emph{When to stop (Sec.~\ref{sec:count})}} \\
C(0.85) $-$ always one & -- & +0.8 [$-$4.2, +5.8] & 5 / 4 & $1.000$ \\
Spread rule $-$ always two & -- & +0.8 [0.0, +2.5] & 1 / 0 & $1.000$ \\
Spread rule $-$ always one & -- & +5.8 [+1.7, +10.0] & 7 / 0 & $0.016$ \\
\bottomrule
\end{tabular}
\end{table}

Table~\ref{tab:pairs} gives the test results behind Sec.~\ref{sec:results}. For when to stop, the first row uses the first 120 layouts, and the other two rows use the 120 additional layouts (240--359). On the basic part after one touch, no two of the four combinations in Table~\ref{tab:split} differed significantly. \Ours{} minus \Fix{} was \MainDFixVisTwenty{} at a visible length of 20\,mm and \MainDFixVisTwentyFive{} at 25\,mm (after one touch, points with 95\% CI, 60 layouts each).

The first touch of \Ours{} was outside the body (at least 3\,mm in front of the front edge or 5\,mm past the back edge) in \MainOursOutside{} of layouts. Because the finger is wide, its pad still caught a body edge in \MainOursObsPad{} of layouts. The finger landed on the flange in \MainOursObsFlange, on the table in \MainOursObsMiss, and with the fingertip center on the body in the rest.

On the part with a box, \Ours{} was \BoxDHitUncTwoPt{} points higher than \HitUnc{} after two touches. In the \BoxStillTwoN{} layouts where the part moved by at most 2\,mm under both rules, success was \BoxStillTwoOurs{} for \Ours{} and \BoxStillTwoHitUnc{} for \HitUnc, a smaller gap, so part of the gap comes from motion. The first touch of \Rand{} moved the part by more than 2\,mm in \BoxRandMovedOne{} layouts, and all of these grasps failed. These touches were all near or beyond the back end of the box.

Failed grasps often moved the part a lot. In the touch-count experiment, \MainBranchFailMoved{} of \MainBranchFailN{} failures moved it by more than 10\,mm (median \MainBranchFailMedian). In the 240-layout comparison (\Ours, \Unc, and \Rand, after one and after two touches), \MainFailMoved{} of \MainFailN{} failures did (median \MainFailMedian).

\section{Reproduction}\label{app:repro}
Code, the trained predictor, all raw results, and videos are at \url{https://github.com/Nishina-N/Physics-Informed-Touch-Selection}. The environment is Python 3.11 with MuJoCo 3.14, mink 1.3, and scikit-learn 1.8.0 (locked in \texttt{uv.lock}).
\begin{footnotesize}
\begin{verbatim}
uv sync
git clone https://github.com/google-deepmind/\
mujoco_menagerie third_party/mujoco_menagerie
git -C third_party/mujoco_menagerie checkout \
  c96a32d28fb5da84da38c1da4d749e7a13212855
# numbers and figures from the stored results
uv run python paper/make_numbers.py
uv run python paper/make_figures.py
# retrain the predictor (seconds)
uv run python train_predictor.py
# rerun everything (k = 0..n-1 in parallel)
uv run python gen_grasp_data.py 0 2 8000  # hours
# main setting: hit/no-hit from fingertip height
export OBS_MODE=2 OBS_HEIGHT=5.5 OBS_NOISE=1 \
  RESULTS_DIR=results/height
for R in voi,unc,rand hitunc geom \
  fixshape geomtouch geomgrasp; do
  TSEL_RULES=$R uv run python run_touchsel.py \
    0 2 240 predictor.pkl; done
uv run python run_branch.py 0 2 120 predictor.pkl
# part with a box
PART_BOX=1 RESULTS_DIR=results/box \
  TSEL_RULES=voi,hitunc,unc,rand uv run python \
  run_touchsel.py 0 2 240 predictor.pkl
uv run python tools/camera_accuracy.py 0 240
uv run python tools/yaw_noise.py 0 240
uv run python run_vlm_compare.py 0 2 60
uv run python run_vlm_point.py sim 0 2 60
# SmolVLM answers (GPU), also with
#   --model HuggingFaceTB/SmolVLM-Instruct
#   --prompt informed
uv pip install transformers torch
uv run python run_vlm_point.py ask
# additional layouts 240-359 for the stopping rule
RESULTS_DIR=results/height_holdout \
  LAYOUT_START=240 uv run python \
  run_branch.py 0 2 120 predictor.pkl
# reference settings, same commands: OBS_NOISE=0
# (results/height_nonoise); hit/no-hit from geometry
# (no OBS_HEIGHT, results/obs2); four outcomes
# (OBS_MODE=4, results/)
\end{verbatim}
\end{footnotesize}
\texttt{tools/touch\_sweep.py} produces Table~\ref{tab:sweep}. \texttt{paper/make\_numbers.py} regenerates the success rates, their differences, and the result tables from the stored results. The touch sweep (Table~\ref{tab:sweep}) and a few values quoted in the text were computed separately. \texttt{paper/make\_figures.py} redraws Figs.~\ref{fig:vis} and~\ref{fig:calib}; the scripts for the other figures are in \texttt{tools/}. \texttt{train\_predictor.py} reproduces \texttt{predictor.pkl}. Fixed random seeds make reruns match the stored results. In the code, \Ours, \HitUnc, \Unc, \Rand, \Geom, and \Fix{} are called \texttt{voi}, \texttt{hitunc}, \texttt{unc}, \texttt{rand}, \texttt{geom}, and \texttt{fixshape}. With the main settings, \texttt{view\_trial.py 56 --rule voi} shows the trial in Fig.~\ref{fig:layout56}.

\end{document}